\documentclass[10pt,twocolumn,letterpaper]{article}

\usepackage[pagenumbers]{cvpr}

\usepackage{xspace}
\newcommand{\paper}{AnticipSteer\xspace}
\usepackage{booktabs}
\usepackage{multirow}
\usepackage{amsmath,amssymb}
\usepackage{cuted}
\usepackage{capt-of}
\usepackage{tikz}
\usetikzlibrary{positioning,fit,backgrounds,arrows.meta,calc}

\definecolor{cvprblue}{rgb}{0.21,0.49,0.74}
\usepackage[pagebackref,breaklinks,colorlinks,allcolors=cvprblue]{hyperref}

\def\confName{CVPR}
\def\confYear{2027}

\title{AnticipSteer: Closed-Loop Anticipatory Steering of Motion Diffusion\\in Real Crowds}

\author{
Lu Dong$^{1,2,*}$ \quad
Deep Patel$^{2}$ \quad
Iain Melvin$^{2}$ \quad
Ruiqi Xian$^{3}$ \quad
Xiao Wang$^{1}$ \\
Martin Renqiang Min$^{2}$ \quad
Ifeoma Nwogu$^{1}$ \\[4pt]
$^{1}$University at Buffalo, SUNY \quad
$^{2}$NEC Laboratories America \quad
$^{3}$University of Maryland
}

\makeatletter
\apptocmd{\@maketitle}{\vspace*{-6mm}}{}{}
\makeatother

\begin{document}
\maketitle
{\let\thefootnote\relax\footnotetext{$^{*}$Work initiated during an internship at NEC Laboratories America and completed at the University at Buffalo, SUNY.}}
\begin{strip}
\centering
\includegraphics[width=\linewidth]{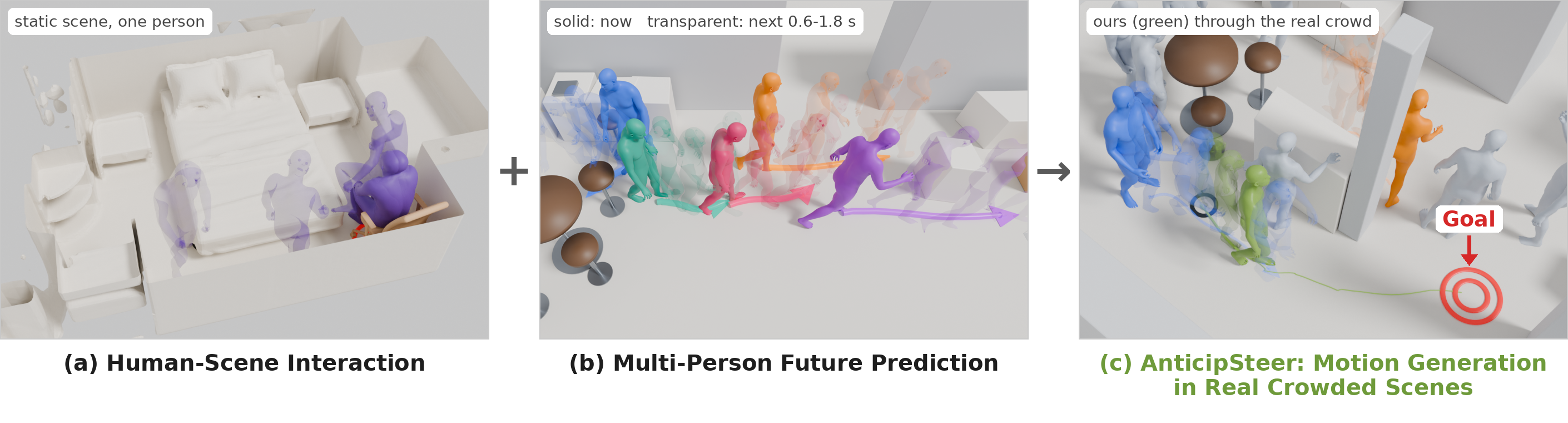}
\captionsetup{hypcap=false}
\captionof{figure}{\textbf{Human motion generation in real crowded scenes.}
(a) Human-scene interaction generates goal-directed whole-body motion, but in a static scene (a TRUMANS~\cite{jiang2024trumans} recording).
(b) Multi-person forecasting predicts where the people of a real kitchen~\cite{tanke2023hik} will be in the next seconds, but generates no motion.
(c) \paper{} combines both: it generates one person (green) who walks to a goal among people replayed exactly as recorded, anticipating and avoiding them.}
\captionsetup{hypcap=true}
\label{fig:teaser}%
\end{strip}

\begin{abstract}
Generating goal-directed whole-body human motion among moving people is key to populating virtual environments and to synthesizing training data for humanoid robots, yet remains challenging: pretrained motion generators are unaware of other people, avoiding them requires anticipating where they will be, and forecasts of human motion are inevitably imperfect.
Prior methods either generate whole-body motion in static scenes without people, or steer a point or a disc through a crowd and leave the arms and legs unchecked.
We propose AnticipSteer, a closed-loop framework that steers a frozen motion diffusion model through real crowds without retraining it.
First, a learned forecaster predicts several futures of every surrounding person, and a time-aligned whole-body collision risk over these futures guides each denoising step.
Second, a receding-horizon planner re-observes, re-predicts and re-plans every second, so that only the most reliable part of each forecast is used.
We also introduce a leave-one-out replay protocol on Humans in Kitchens, which removes one real walker and regenerates them among the recorded people, with every metric calibrated against the real walker.
On 277 real tasks, AnticipSteer reduces body-contact frames from 10.85\% for the unguided generator to 0.81\%, below the 1.94\% of the real walkers, and outperforms reactive crowd-navigation baselines while still reaching the goal.
Our analysis further shows that closing the loop raises the forecast error the system can tolerate from about 0.4\,m to 1.10\,m at 3\,s, turning imperfect forecasts from harmful into helpful.
\end{abstract}

\section{Introduction}
\label{sec:intro}

Kitchens, offices and corridors are shared spaces.
Generating the motion of a person who walks through them to a goal, among people who keep moving, is essential for populating virtual environments, for synthesizing training data for humanoid robots, and for evaluating social navigation.
The setting is challenging for three reasons.
First, pretrained motion generators have never seen other people: asked to walk from the sink to the coffee machine, they walk through whoever stands in between.
Second, avoiding people requires knowing where they will be, not where they are, yet people in a kitchen stop, turn and change their minds within a second or two, so any forecast is imperfect, and steering away from a wrong forecast can steer into the real person.
Third, collisions involve the whole body: arms and legs touch others even when the torso keeps its distance.
As a result, a state-of-the-art generator is in body contact with others in 10.85\% of its frames on real kitchen recordings, against 1.94\% for the real walkers in the same situations (\cref{fig:teaser}).
Our goal is thus to make a pretrained generator anticipate the people around it, avoid them with its whole body, and stay robust to forecast errors.

Existing methods each meet only part of this goal.
Human-scene interaction (HSI) generation~\cite{wang2022humanise,huang2023scenediffuser,jiang2024trumans,jiang2024lingo} produces goal-directed whole-body motion, but in a static scene without other people.
Multi-person motion forecasting~\cite{alahi2016social,gupta2018socialgan,salzmann2020trajectron,tanke2023hik} predicts how people will move, but cannot be told to reach a goal, and its predictions are not used to generate motion.
Crowd-navigation models such as ORCA~\cite{vandenberg2011orca} and social forces~\cite{helbing1995social} do steer an agent among people, but they plan a point or a disc: when a generator follows their path, its torso stays clear while its arms and legs still touch people.
Guided motion diffusion~\cite{karunratanakul2023gmd,xie2024omnicontrol} steers a generator around static obstacles, but not around people whose future positions are uncertain.

\begin{figure*}[t]
\centering
\includegraphics[width=\linewidth]{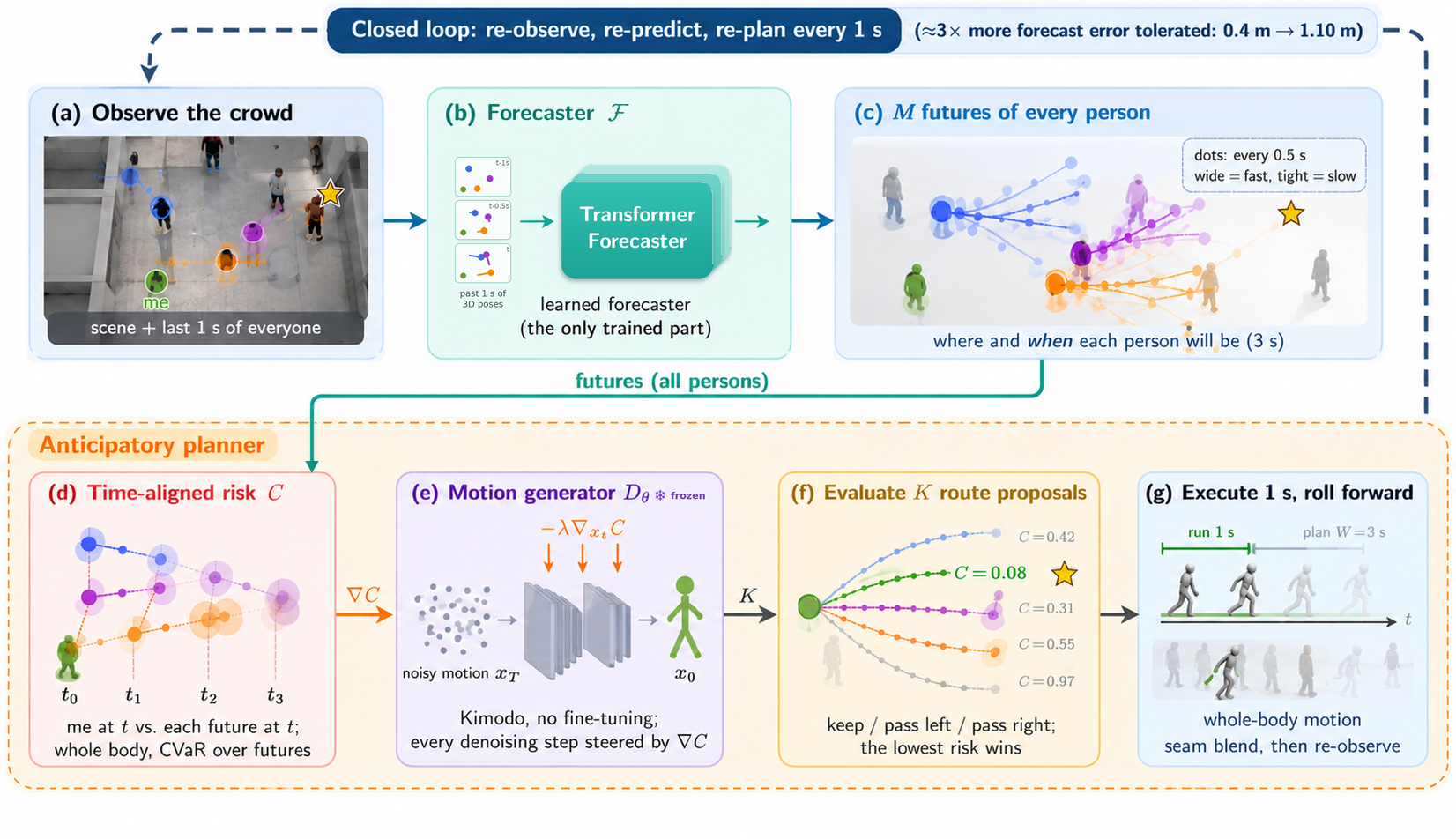}
\caption{\textbf{Overview of \paper.} (a--c) A learned forecaster, the only trained component, predicts $M$ futures of every other person. (d) A time-aligned risk compares the generated body at frame $t$ only with frame $t$ of each future. (e) Its gradient steers every denoising step of a frozen motion generator. (f) The safest of $K$ route proposals is kept. (g) Its first second is executed before the loop restarts.}
\label{fig:overview}
\end{figure*}

Our key observation is that an imperfect forecast is still useful if it is used in the right way: inside generation, on the whole body, and only for as long as it can be trusted.
\paper realizes this idea in a closed-loop design (\cref{fig:overview}).
A learned forecaster predicts several futures of every other person.
A time-aligned whole-body risk compares frame $t$ of the generated body only with frame $t$ of each predicted future, so that passing behind someone who has already left is free, and its gradient is propagated through a frozen motion diffusion model, Kimodo~\cite{rempe2026kimodo}, to steer every denoising step.
Finally, a receding-horizon planner executes one second of the best of a few route proposals, then re-observes the scene, re-predicts and re-plans.
In this way, the forecaster tells where the others will be, the risk decides how the whole body avoids them, and the feedback loop limits the damage of forecast errors.

Another limitation lies in evaluation.
Benchmarks for motion generation contain static scenes, and crowd benchmarks use synthetic or model-generated agents, so neither tells how a generator behaves among real people.
We therefore propose a leave-one-out replay protocol on Humans in Kitchens (HIK)~\cite{tanke2023hik}, a dataset of up to 16 people sharing real kitchens: one walking person is removed and regenerated from the same start, goal and time window, while all others are replayed from the recording.
Since real people brush against each other (1.94\% of their frames show body contact), every safety metric is reported against the real walker of the same task rather than against zero.

On the 277 tasks of the held-out kitchen, \paper reduces body contact from 10.85\% of the frames to 0.81\%, below that of the real walkers, whereas rejection sampling, pelvis-only planners and reactive crowd-navigation models that drive the same generator remain between 7.46\% and 10.13\%.
Our analysis explains where the gain comes from.
When the others are predicted once for the whole motion (open loop), forecasts help only below an error of about 0.4\,m at 3\,s, and constant-velocity extrapolation, which lies above it, is worse than no prediction (\cref{fig:threshold}).
Re-planning every second uses only the first second of each forecast and corrects the rest as soon as the others are observed again, which moves the threshold to about 1.10\,m, almost three times further, so that constant velocity now helps as well.

In summary, our contributions are threefold:
\begin{itemize}
\item We propose \paper, a closed-loop framework that anticipates, steers and re-plans without retraining the generator: a multi-hypothesis forecaster predicts the others, a time-aligned whole-body risk over its futures steers every denoising step of a frozen generator, and receding-horizon re-planning keeps the system robust to forecast errors.
\item We introduce a leave-one-out replay protocol on real multi-person recordings, which makes motion generation among real people measurable and calibrates every metric against the real walker.
\item Extensive experiments show that \paper reduces body contact from 10.85\% to 0.81\% on 277 real tasks and from 11.36\% for scene-only guidance to 1.44\% in TRUMANS scenes with an inserted pedestrian, outperforming sampling-based, planning-based and crowd-navigation baselines; our analysis shows that closed-loop feedback raises the tolerable forecast error from about 0.4\,m to 1.10\,m at 3\,s.
\end{itemize}

\section{Related Work}
\label{sec:related}

\paragraph{Human-scene interaction generation.}
Early work places static bodies in scanned scenes~\cite{hassan2019prox,zhang2020psi,hassan2021posa} and later synthesizes scene-aware motion~\cite{wang2021synthesizing,hassan2021samp,zhao2023dimos}.
HUMANISE~\cite{wang2022humanise} and SceneDiffuser~\cite{huang2023scenediffuser} generate goal-directed motion in scanned 3D scenes; TRUMANS~\cite{jiang2024trumans} scales HSI capture and LINGO~\cite{jiang2024lingo} conditions on language.
Scene affordances can bridge language and scene-grounded motion~\cite{wang2024affordmotion}, SceMoS~\cite{scemos} plans motion tokens from a bird's-eye view of the scene and refines them with local height maps, and physics-based controllers unify several interaction skills in one policy~\cite{xiao2024unihsi,pan2025tokenhsi}.
These methods assume a static scene without other people.
Dyn-HSI~\cite{wang2026dynhsi} lets the scene change during generation and re-plans after each change; its changes are discrete object events and its response is reactive.
We address continuously moving people whose future must be anticipated, and we evaluate inside real crowds rather than in synthetic or static scenes.

\paragraph{Forecasting and crowd navigation.}
Pedestrian trajectory forecasting~\cite{alahi2016social,gupta2018socialgan,salzmann2020trajectron,yuan2021agentformer} and multi-person pose forecasting~\cite{wang2021mrt,tanke2023hik} predict the future of observed people from their history.
Crowd simulation and robot navigation steer an agent among people with reactive models such as social forces~\cite{helbing1995social,helbing2000panic} and reciprocal velocity obstacles (ORCA)~\cite{vandenberg2011orca}, or with prediction-based planners whose difficulties in dense crowds are well documented~\cite{trautman2010freezing,mavrogiannis2023survey}.
These methods plan a point or a disc and do not produce whole-body motion.
Closest to our setting, TRACE and PACER~\cite{rempe2023trace} animate pedestrians with a guided trajectory diffusion model whose 2D plans are tracked by a physics-based controller and re-planned periodically; collision avoidance there acts on discs whose futures are sampled jointly, so all pedestrians are generated and can yield to each other, as in multi-human motion generation~\cite{liang2024intergen}, and evaluation uses synthetic or model-generated crowds.
We instead generate one person among recorded, non-reactive people, use the forecast inside a frozen full-body generator through a whole-body risk, and show how forecast accuracy and re-planning decide whether anticipation helps.

\paragraph{Guided and controllable motion diffusion.}
Motion diffusion models~\cite{tevet2023mdm,zhang2024motiondiffuse,chen2023mld} are controlled through inpainting or test-time guidance, composed as priors~\cite{shafir2024priormdm}, or run autoregressively for real-time control~\cite{zhao2025dartcontrol}. GMD~\cite{karunratanakul2023gmd} guides trajectories toward goals and around static obstacles, and OmniControl~\cite{xie2024omnicontrol} adds joint-level spatial control. Kimodo~\cite{rempe2026kimodo} scales kinematic motion diffusion to 700\,h of motion capture and supports keyframes and 2D paths by inpainting.
Test-time guidance~\cite{dhariwal2021diffusion,chung2023dps} leaves the model unchanged: at each denoising step it moves the sample along the gradient of a cost, so that the final motion has a low cost.
We use this mechanism, but steer the generator around moving people instead of static obstacles: our cost compares the generated body at each frame with where the others are predicted to be at that frame.

\paragraph{Planning with learned models.}
Receding-horizon control~\cite{camacho2007mpc} with learned dynamics models~\cite{chua2018pets} and planning inside learned world models~\cite{ha2018worldmodels,hafner2020dreamer} are standard in control and reinforcement learning; diffusion models have been used as trajectory planners~\cite{janner2022diffuser} and closed with physics simulation for character control~\cite{tevet2025closd}.
These methods model the dynamics of the controlled agent itself.
Our planner instead uses a learned model of the \emph{other} agents inside a whole-body generator, and we show that closing the loop changes how accurate that model must be.
Autonomous driving evaluates planners against logged, non-reactive agents~\cite{gulino2023waymax}; our replay protocol follows the same principle for whole-body human motion.

\section{Method}
\label{sec:method}

\paragraph{Problem definition.}
Given a scene with static furniture and $J$ other people whose bodies $P_{j,t}$, $j=1,\dots,J$, are observed only up to the current time, a target person must walk from a start pose to a goal position $g$ within a given time window of $T$ frames.
We generate a whole-body motion $x$ that reaches $g$, looks natural, and keeps clear of furniture and people at every frame.
\paper has three parts (\cref{fig:overview}): a frozen generator that proposes motion (\cref{sec:generator}), a multi-hypothesis forecaster that predicts the others (\cref{sec:predictor}), and a planner that couples the two through a time-aligned risk (\cref{sec:risk}), its guidance of the denoising process (\cref{sec:guidance}) and a receding-horizon loop (\cref{sec:mpc}).

\subsection{Frozen generator and body model}
\label{sec:generator}
A large pretrained generator already produces natural goal-directed walking, so we keep it frozen and only steer it.
We use Kimodo~\cite{rempe2026kimodo} with its released weights: a kinematic diffusion model with a cosine DDPM schedule~\cite{ho2020ddpm}, sampled with DDIM~\cite{song2021ddim}, whose denoiser $D_\theta(x_t, t, c)$, with frozen weights $\theta$, predicts the clean motion $\hat{x}_0$ from the noisy sample $x_t$ at denoising step $t$ and the conditioning $c$ (text and constraints), in two stages (root, then body).
A motion is a sequence of per-frame features: smoothed root position and heading, root-relative joint positions, joint rotations, joint velocities and foot contacts.
Start and goal are given as 2D root waypoints and previously executed motion as full-body keyframes, both through Kimodo's inpainting.

Kimodo and HIK use different skeletons, so both are reduced to the 16 joints they share and approximated by 15 capsules (radii 4--14\,cm); collisions are then measured identically for generated and recorded people, with the whole body, and differentiably.
The signed clearance of two bodies $B$ and $B'$ is $d(B,B') = \min_{a,b}\big(\mathrm{dist}(s_a, s'_b) - r_a - r_b\big)$, where $s_a$ and $s'_b$ are the axis segments of capsule $a$ of $B$ and capsule $b$ of $B'$, $r_a$ and $r_b$ their radii, and $\mathrm{dist}$ the distance between two segments; it is negative under penetration and differentiable almost everywhere.

\subsection{Forecasting the others}
\label{sec:predictor}
Avoiding people who move requires knowing where they will be.
A \emph{forecaster} provides this: at the current time $\tau$, it maps the observed history of every other person $j$ to $M$ possible futures $\{P^{(m)}_{j,t}\}_{m=1}^{M}$ of the coming frames $t>\tau$.
The planner uses only this interface, so any forecaster can be plugged in.

Our forecaster is intentionally small, since our analysis (\cref{sec:threshold}) characterizes safety as a function of forecast accuracy and thus applies to any forecaster.
For each person it takes, in an agent-centric frame, the pelvis position and heading over the last second and the relative position, velocity and heading of the 8 nearest people, encodes them with a 3-layer transformer, and outputs $M{=}4$ pelvis trajectories over 10\,s (every 0.2\,s) with mode scores $s$.
It is trained on HIK kitchens A--C with a winner-takes-all loss,
\begin{equation}
\mathcal{L} = e^{(m^\star)} + 0.05\,\tfrac{1}{M}\textstyle\sum_{m} e^{(m)} + 0.1\,\mathrm{CE}(s, m^\star),
\label{eq:wta}
\end{equation}
where $e^{(m)}$ is the average displacement error of trajectory $m$ to the recorded future, $m^\star{=}\arg\min_m e^{(m)}$ is the best trajectory, and CE is the cross-entropy between the mode scores $s$ and $m^\star$; kitchen D is held out for all experiments.
On people moving in kitchen D it reaches a min-of-4 displacement error over 10\,s of 0.82\,m, versus 1.60\,m for no prediction and 1.80\,m for constant velocity, which drifts as people stop and turn.
Predicted pelvis paths are turned into bodies by translating the current pose.
The forecaster ignores what the generated person will do: it models the exogenous dynamics of the others, not their reaction to a candidate motion, matching the non-reactive replay used for evaluation (\cref{sec:protocol}).

\subsection{Time-aligned whole-body risk}
\label{sec:risk}
The forecasts say when each person will be where; the risk should use this timing and should cover the whole body.
Let $B_t(x)$ be the generated body at frame $t$ of the motion $x$. For one predicted future $m$,
\begin{equation}
c^{(m)}(x) = \sum_{t=1}^{T} \sum_{j=1}^{J} \operatorname{ReLU}\!\big(d_{\text{safe}} - d(B_t(x), P^{(m)}_{j,t})\big),
\label{eq:cost}
\end{equation}
with the clearance $d$ of \cref{sec:generator} and a safety margin $d_{\text{safe}}{=}0.1$\,m.
The cost is \emph{time-aligned}: frame $t$ is compared only with frame $t$ of each future, not with current positions, nor with the union of predicted paths, so passing behind a person is free and waiting for a gap is rewarded.
It is also \emph{whole-body}: arms and legs count, not only a pelvis disc.
The $M$ futures are aggregated with $\mathrm{CVaR}_{\alpha}$~\cite{rockafellar2000cvar}, the mean of the $M_\alpha = \lceil \alpha M \rceil$ largest costs, and a furniture term $c_{\text{scene}}$, the depth of the pelvis, chest, neck and knees inside furniture boxes plus a 5\,cm margin, completes the planning cost
\begin{equation}
C(x) = \frac{1}{M_\alpha} \sum_{m \in \mathcal{M}_\alpha(x)} c^{(m)}(x) + w_s\, c_{\text{scene}}(x),
\label{eq:plan}
\end{equation}
where $\mathcal{M}_\alpha(x)$ holds the $M_\alpha$ futures with the largest cost and $w_s$ weights the furniture term; we use $\alpha{=}0.3$ ($M_\alpha{=}2$) and $w_s{=}1$.

\subsection{Guiding a frozen generator}
\label{sec:guidance}
The risk has to change the motion without retraining the generator and without breaking its naturalness.
Joint positions are an affine function of Kimodo's normalized features, so $C(\hat{x}_0)$ and its gradient are cheap.
Editing $\hat{x}_0$ directly, as is common, fails for a generator with redundant features: the edit moves position features but not rotations and velocities, so later steps undo it or the cost is ``solved'' by high-frequency pelvis motion.
We instead propagate the gradient through the frozen denoiser to the noisy sample,
\begin{equation}
x_t \leftarrow x_t - \lambda \, \frac{\sqrt{|x_t|}}{\lVert u \rVert} \, u, \qquad u = \nabla_{x_t} C\big(D_\theta(x_t, t, c)\big),
\label{eq:guidance}
\end{equation}
twice per denoising step from 10\% of the steps onward, after which the DDIM step is taken with the recomputed $\hat{x}_0$.
Here $t$ is the denoising step, not a frame, and $|x_t|$ is the number of elements of $x_t$, so that $\lambda$ is the root-mean-square step per feature; elements are clipped to $\pm 10\lambda$.
Because the change is realized by the denoiser itself, all features stay consistent.

\subsection{Closing the loop}
\label{sec:mpc}
A forecast is most reliable in its first second, and its error grows with the horizon.
Generating the whole motion once (\emph{open loop}) nevertheless relies on forecasts over the entire task, 3--10\,s.
Our planner instead works in windows of $W{=}3$\,s and executes only the first $E{=}1$\,s before re-observing and re-predicting (\emph{closed loop}).
Each window ends at a 2D root waypoint $q$ on the line to the goal at the on-schedule distance; $K{=}5$ \emph{route proposals} shift it sideways and the safest is kept,
\begin{equation}
q_k = q + \delta_k\, n_\perp, \qquad k^\star = \arg\min_{k}\; C\big(x^{(k)}\big),
\label{eq:select}
\end{equation}
with offsets $\delta_k \in \{0, \pm 0.4, \pm 0.8\}$\,m along the unit normal $n_\perp$ of the walking direction (pass straight, left, right).
For every proposal $k$, a motion $x^{(k)}$ is sampled with risk guidance toward $q_k$ and scored with $C$ under the current forecast; proposal $k^\star$ is executed.
Continuity is enforced by pinning the first 4 frames of a window to the last executed frames.
Pinning alone leaves a seam, where the limbs are replanned from scratch and most remaining limb contacts occur.
We therefore \emph{blend} the first $F{=}24$ frames (0.8\,s) of each executed segment linearly from the continuation planned in the previous window to the new plan.
\section{Leave-One-Out Replay Protocol}
\label{sec:protocol}

Evaluating motion generation among people requires two things that existing benchmarks lack: other people who move as real people do, and a real person in the same situation to compare with.
Our protocol obtains both from a recording of real people: it removes one walker, regenerates them, and replays everyone else.

\paragraph{Data.}
Humans in Kitchens (HIK)~\cite{tanke2023hik} contains 7.3\,h of up to 16 people in four real kitchens (A--D) at 25\,fps, with per-frame activity labels and furniture boxes.
It provides 3D human poses as 29-joint global-coordinate sequences: 24 SMPL-equivalent~\cite{loper2015smpl} body joints and five OpenPose-style facial landmarks.
Following its forecasting protocol, kitchen D is held out: the learned forecaster is trained on A--C, and nothing else is trained.

\paragraph{Tasks.}
Every contiguous segment labeled ``walking'' that lasts 3--10\,s and moves the pelvis by at least 2\,m defines one task, with the start pose and time, the goal (final pelvis position) and the duration taken from the recording.
Kitchen D yields 277 tasks (median 6.5\,s, 3.3\,m).
For ablations we use the 64 tasks in which the real walker comes closest to another person (the crowded subset).

\paragraph{Replay.}
As in log-replay evaluation for autonomous driving~\cite{gulino2023waymax}, replayed people do not react to the generated person.
This makes every method face exactly the same situation and keeps the comparison with the real walker meaningful, at the price of not rewarding behavior that would make others yield (\cref{sec:limitations}).

\paragraph{Safety metrics.}
All metrics use the capsule clearance of \cref{sec:generator}.
Real people in HIK touch, for example when arms brush while passing: the real walkers show contact in 1.94\% of their frames and a penetration deeper than 5\,cm in 17.0\% of their tasks, but their torso almost never overlaps anyone (0.02\% of frames, 0\% of tasks).
We report the contact rate (frames with negative clearance to anyone), the torso contact rate, the share of tasks with a $>$5\,cm penetration of any capsule (pen.) and of a torso capsule (torso pen.), furniture penetration (frames with a torso joint inside a box) and the goal error.

\paragraph{Naturalness metrics.}
Since HIK has no learned motion encoder, we compare distributions directly with the real walkers of the same tasks: Fr\'echet distances between Gaussian fits of heading-normalized, pelvis-relative poses (FD$_\text{pose}$) and of joint velocities (FD$_\text{vel}$), and foot skating (horizontal ankle speed during ground contact).
\section{Experiments}
\label{sec:experiments}

\subsection{Experimental setup}
\paragraph{Implementation.}
We use Kimodo-SOMA-RP-v1.1 with the prompt ``A person walks.'', its default classifier-free guidance~\cite{ho2022cfg} and foot post-processing, and 50 DDIM steps.
Guidance uses $\lambda{=}0.02$ and no temporal discount.
Results are pooled over one to three independent samples (seeds) per task, and up to six on the crowded subset, as listed in \cref{tab:main}; $p$-values are one-sided Wilcoxon signed-rank tests on per-task means.
On one RTX PRO 6000, a 6.8\,s walk is generated in about 3\,s in open loop, faster than real time, and in about 50\,s in closed loop, which samples five guided proposals for every executed second.

\paragraph{Baselines.}
All baselines drive the same frozen generator and see the same information.
Kimodo with start and goal only is the unguided generator.
Best-of-8 samples eight unguided motions and keeps the one with the lowest predicted risk $C$ under the learned forecaster.
Three planners produce a timed pelvis path that the generator follows through dense root waypoints (every 0.5\,s), without guidance: a detour planner that chooses among seven Bezier detours, smooth paths to the goal that are straight or bend up to 1.2\,m to either side, the one with the lowest time-aligned risk of a pelvis disc under the learned forecaster; and the reactive crowd-navigation models ORCA~\cite{vandenberg2011orca} and social force~\cite{helbing1995social}, simulated at 25\,fps against the replayed people and the furniture.
Since the replayed people do not yield, ORCA takes full responsibility for avoidance; radii are set from the real walkers (see the supplementary).
Open-loop variants of \paper generate the whole motion once with risk guidance, predicting the others at the start; closed-loop variants re-plan every second.
For each we compare four forecasters: \emph{no prediction} (everyone keeps their current pose), \emph{constant velocity} (the current pose translated along the recent pelvis velocity), the \emph{learned} forecaster, and, as an upper bound, the \emph{recorded} future.

\subsection{Results}
\begin{table*}[t]
\centering
\small
\setlength{\tabcolsep}{3.5pt}
\resizebox{\linewidth}{!}{%
\begin{tabular}{l|cccccc|cccc}
\toprule
& \multicolumn{6}{c|}{all 277 tasks} & \multicolumn{4}{c}{64 most crowded tasks} \\
Method & contact$\downarrow$ & torso$\downarrow$ & pen.$\downarrow$ & torso pen.$\downarrow$ & furn.$\downarrow$ & goal err.$\downarrow$ & contact$\downarrow$ & pen.$\downarrow$ & torso pen.$\downarrow$ & runs \\
& \% frames & \% frames & \% tasks & \% tasks & \% frames & m & \% frames & \% tasks & \% tasks & \\
\midrule
Real person (reference) & 1.94 & 0.02 & 17.0 & 0.0 & 0.00 & 0.00 & 5.34 & 51.6 & 0.0 &  \\
\midrule
Kimodo, start + goal only & 10.85 & 4.45 & 52.3 & 32.9 & 1.99 & 0.04 & 20.52 & 81.8 & 59.6 & 2/6 \\
Best-of-8 by predicted risk & 7.64 & 2.95 & 47.5 & 28.0 & 0.54 & 0.04 & 13.99 & 76.6 & 48.4 & 2/2 \\
Detour planner (pelvis) $\to$ Kimodo & 7.46 & 1.84 & 37.4 & 13.9 & 1.00 & 0.04 & 16.79 & 72.7 & 32.0 & 2/2 \\
ORCA~\cite{vandenberg2011orca} $\to$ Kimodo & 10.13 & 0.53 & 43.0 & 3.2 & 1.90 & 0.36 & 20.98 & 78.1 & 7.8 & 2/2 \\
Social force~\cite{helbing1995social} $\to$ Kimodo & 8.79 & 0.52 & 39.2 & 3.4 & 0.05 & 0.81 & 17.46 & 69.5 & 6.2 & 2/2 \\
\midrule
Open loop, no prediction & 2.37 & 0.91 & 20.9 & 9.0 & 0.10 & 0.04 & 5.71 & 43.8 & 20.6 & 2/6 \\
Open loop, constant velocity & 3.34 & 1.24 & 24.5 & 12.5 & 0.08 & 0.04 & 7.87 & 54.7 & 29.2 & 2/3 \\
Open loop, learned forecaster & 2.07 & 0.59 & 20.9 & 9.0 & 0.13 & 0.04 & 4.32 & 40.6 & 20.3 & 2/6 \\
\midrule
Closed loop, no prediction & 1.85 & 0.43 & 17.8 & 3.9 & 0.01 & 0.03 & 4.08 & 38.3 & 11.3 & 3/4 \\
Closed loop, constant velocity & 1.54 & 0.35 & 17.1 & 5.2 & 0.01 & 0.03 & 3.06 & 32.4 & 9.4 & 3/4 \\
\textbf{Closed loop, learned forecaster (ours)} & 0.81 & 0.13 & 11.4 & 2.5 & 0.04 & 0.04 & 1.46 & 23.4 & 5.5 & 3/4 \\
\midrule
\textcolor{black!55}{Open loop, recorded future (oracle)} & 0.33 & 0.07 & 6.1 & 2.0 & 0.11 & 0.04 & 0.89 & 15.1 & 4.2 & 2/3 \\
\textcolor{black!55}{Closed loop, recorded future (oracle)} & 0.21 & 0.04 & 2.9 & 0.7 & 0.01 & 0.03 & 0.47 & 10.9 & 2.3 & 1/2 \\
\bottomrule
\end{tabular}}
\caption{\textbf{Leave-one-out replay on HIK kitchen D.} Metrics are defined in \cref{sec:protocol}; pen.: tasks with a $>$5\,cm penetration, furn.: furniture penetration. Runs: samples per task (all / crowded tasks). Gray: privileged access to the recorded future.}
\label{tab:main}
\end{table*}

\Cref{tab:main} reports all methods on the 277 tasks and on the crowded subset; its lower blocks add the components of \paper one by one.
The unguided generator reaches the goal precisely but ignores the others: it is in contact in 10.85\% of its frames and its torso penetrates someone in 32.9\% of the tasks, which never happens for the real walkers.

\paragraph{Risk guidance.}
Steering the generator with the time-aligned whole-body risk gives the largest gain: even in open loop and without any prediction, contact falls from 10.85\% to 2.37\%.

\paragraph{Forecasting.}
In open loop a forecast adds little and can hurt: the learned forecaster improves over no prediction only modestly (2.37\% $\to$ 2.07\% on all tasks, $p=0.181$; 5.71\% $\to$ 4.32\% on the crowded subset, $p=0.027$), and constant velocity is worse than no prediction (3.34\%).

\paragraph{Closing the loop.}
Re-planning every second improves every safety metric for every forecaster, and now both forecasters help.
With the learned forecaster, contact drops from 2.07\% (open loop) to 0.81\% and torso penetrations from 9.0\% to 2.5\% ($p=1.8\times10^{-5}$ and $3.3\times10^{-8}$); it halves the contact of constant velocity (1.54\% $\to$ 0.81\%, $p=6.0\times10^{-6}$) and of no prediction (1.85\%, $p=7.0\times10^{-8}$).
The full system is in contact less often than the real walkers (1.94\%), but unlike them its torso still penetrates someone in 2.5\% of the tasks (0.7\% with the recorded future).

\subsection{Comparison with existing methods}
\paragraph{Quantitative comparison.}
Selecting the safest of eight unguided samples reduces contact only to 7.64\%: the generator rarely proposes a detour by itself, so there is little to select from.
Planning the pelvis path first helps the torso (13.9\% torso penetrations for the detour planner) but leaves contact at 7.46\%, because a pelvis disc ignores the arms and the planned path is fixed.
The reactive crowd-navigation models keep the torso away from people about as well as our planner (3.2\% and 3.4\% torso penetrations), but they plan a disc: the generated arms and legs still touch people in 10.13\% and 8.79\% of the frames, and both often stall behind people who stand at counters (goal errors of 0.36\,m and 0.81\,m).
The risk must thus act inside generation and on the whole body.

\paragraph{Qualitative comparison.}
\begin{figure}[t]
\centering
\includegraphics[width=\linewidth]{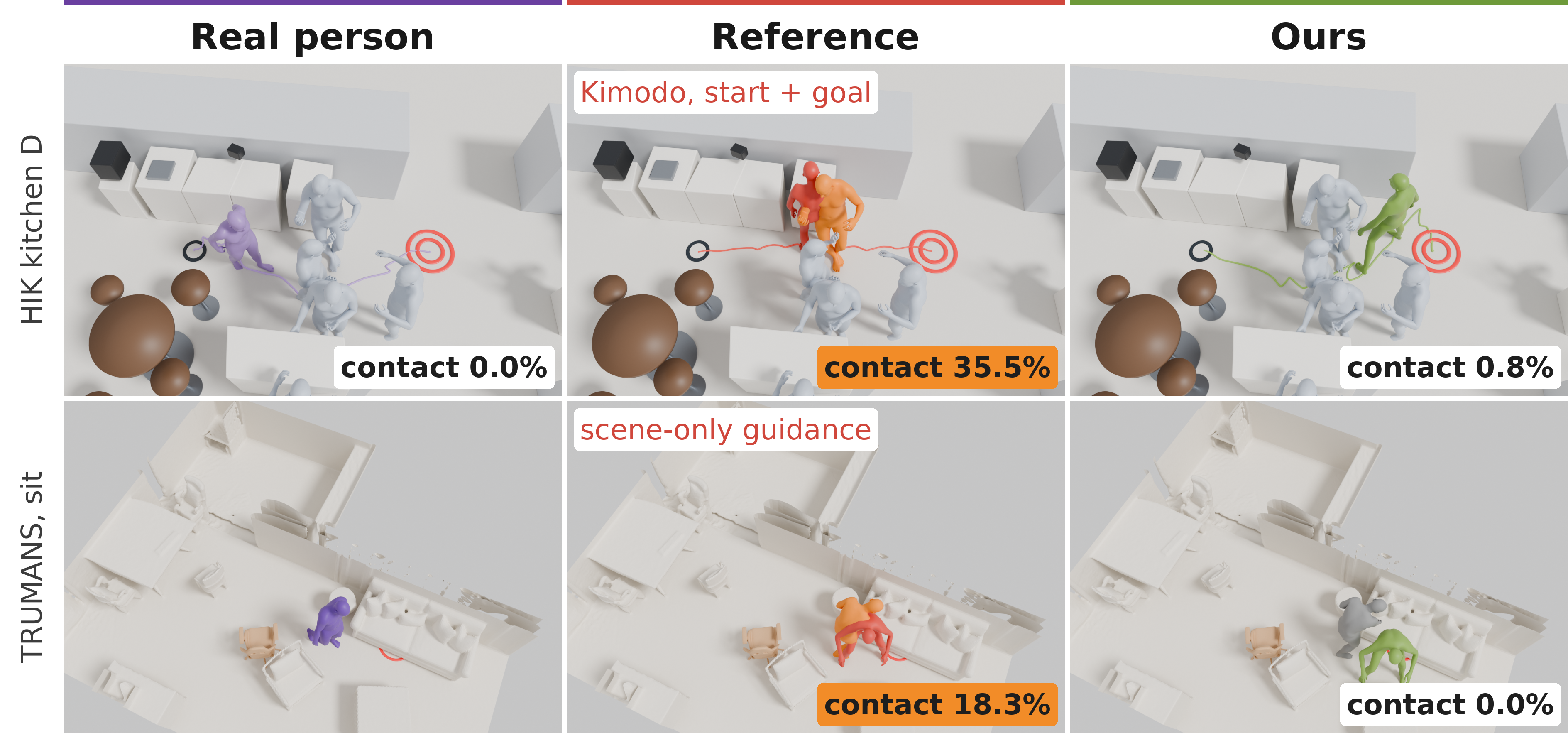}
\caption{\textbf{Qualitative results.} Top: a crowded HIK task; the reference is Kimodo with start and goal only. Bottom: a TRUMANS walk-to-sit with an inserted pedestrian (gray); the reference is scene-only guidance, and ours uses the recorded future of the pedestrian. Tags: contact over the whole task.}
\label{fig:qual_main}
\end{figure}
In the crowded kitchen of \cref{fig:qual_main}, the unguided generator walks into a bystander, whereas \paper keeps clear of them; in the TRUMANS scene, scene-only guidance sits down into the pedestrian's path, which anticipation avoids.

\subsection{Generalization to other scenes}
\label{sec:trumans}
\begin{table}[t]
\centering
\small
\setlength{\tabcolsep}{2.5pt}
\resizebox{\linewidth}{!}{%
\begin{tabular}{l|ccccc|cc}
\toprule
& contact & torso pen. & pen. & scene & goal & \multicolumn{2}{c}{contact by kind} \\
Method (221 scenarios) & \% fr. & \% tasks & \% tasks & \% fr. & m & head-on & crossing \\
\midrule
SceMoS~\cite{scemos} & 3.00 & 10.0 & 19.9 & 8.97 & 2.42 & 3.31 & 3.35 \\
SceMoS + pedestrian in height maps & 3.40 & 11.3 & 21.7 & 8.63 & 2.43 & 4.40 & 3.04 \\
Kimodo, start + goal only & 6.89 & 29.0 & 48.9 & 5.13 & 0.04 & 4.62 & 5.53 \\
Scene-only guidance (ignores people) & 9.03 & 40.3 & 55.2 & 0.10 & 0.04 & 6.05 & 5.37 \\
Scene-only, closed loop & 11.36 & 39.8 & 64.0 & 0.00 & 0.03 & 6.81 & 9.28 \\
Best-of-8 & 6.19 & 25.8 & 47.5 & 6.63 & 0.04 & 4.50 & 6.36 \\
ORCA $\to$ Kimodo & 7.67 & 2.7 & 45.7 & 0.53 & 0.63 & 4.73 & 7.36 \\
Social force $\to$ Kimodo & 6.76 & 5.9 & 43.9 & 0.01 & 0.57 & 6.20 & 7.05 \\
Open loop, no prediction & 8.10 & 38.0 & 54.3 & 0.11 & 0.04 & 5.71 & 4.83 \\
Open loop, learned & 6.43 & 34.8 & 49.3 & 0.12 & 0.04 & 5.72 & 5.53 \\
Closed loop, no prediction & 9.02 & 32.1 & 56.6 & 0.00 & 0.04 & 6.08 & 9.29 \\
Closed loop, constant velocity & 3.50 & 13.6 & 33.7 & 0.00 & 0.03 & 2.79 & 4.09 \\
\textbf{Closed loop, learned (ours)} & 1.44 & 7.0 & 18.3 & 0.00 & 0.04 & 1.90 & 1.22 \\
\textcolor{black!55}{Closed loop, recorded future} & 0.11 & 1.4 & 3.6 & 0.00 & 0.03 & 0.23 & 0.04 \\
\bottomrule
\end{tabular}}
\caption{\textbf{TRUMANS scenes with an inserted pedestrian.} Scene: frames with a torso joint inside the scene mesh; other columns and gray as in \cref{tab:main}.}
\label{tab:trumans}
\end{table}

\paragraph{Setup.}
To test beyond the HIK kitchen, we take the 63 longest walks (4--9\,s) from 18 scenes of the TRUMANS~\cite{jiang2024trumans} test split and insert one pedestrian, a different TRUMANS walking clip placed so that it meets the real path head-on, crosses it, overtakes, or walks in and stops on it (221 scenarios).
The scene is the reconstructed mesh, used as a signed distance field both for the furniture term and for evaluation; the forecaster, trained on HIK only, is used unchanged.
Since the unguided generator cuts through furniture (5.13\% of frames inside the scene) and thus walks other routes than the one the pedestrian was placed on, we compare against scene-only guidance, which avoids the scene but ignores people, as a static HSI generator would, and takes the same feasible routes as our planner.

\paragraph{Results.}
Scene-only guidance walks straight into the pedestrian (11.36\% contact in closed loop).
\paper reduces contact to 1.44\% and torso penetrations from 39.8\% to 7.0\% with no scene penetration, whereas the crowd-navigation planners keep the torso clear but touch the pedestrian with arms and legs (7.67\% and 6.76\%) and stall before the goal.
Within closed loop, the forecasters rank as on HIK (\cref{tab:trumans}).
In open loop, the learned forecaster helps only a little (6.43\% vs.\ 9.03\%): trained on HIK, it predicts that a pedestrian who is standing at the start keeps standing, and a single forecast cannot recover when they start walking.

\paragraph{Comparison with a scene-aware generator.}
SceMoS~\cite{scemos} generates scene-aware motion on TRUMANS from text and maps of the scene; we run its released models on the same scenarios.
It is not conditioned on a goal (goal error 2.4\,m vs.\ 0.03\,m for ours), penetrates the scene mesh in 8.97\% of the frames, and its contact with the pedestrian (3.00\%) is twice ours.
Inserting the pedestrian into its local height maps does not help (3.40\%), since its route is fixed before any height map is read.

\subsection{Analysis and discussion}
\paragraph{How accurate must the forecast be?}
\label{sec:threshold}
\begin{figure}[t]
\centering
\includegraphics[width=\linewidth]{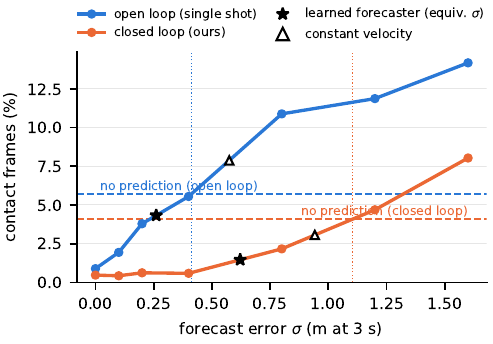}
\caption{\textbf{Closed-loop feedback changes how accurate the forecast must be.} Contact on the 64 crowded tasks when the forecaster is replaced by the recorded future with a controlled error $\sigma$. Dotted: threshold beyond which forecasting is worse than no prediction (dashed). Markers: equivalent error of the two deployable forecasters.}
\label{fig:threshold}
\end{figure}
Why does the same forecaster hurt in open loop and help in closed loop?
To answer, we replace the forecaster by the recorded future of every person, perturbed by an offset that grows linearly in time and reaches a typical error $\sigma$ after 3\,s (\cref{fig:threshold}).
In open loop there is a sharp accuracy threshold.
With the perfect future, open-loop guidance reaches 0.89\% contact.
Contact grows monotonically with the error and crosses the no-prediction level at $\sigma \approx 0.4$\,m; beyond it, guidance steers the person away from where people are predicted to be and into where they actually are.
The two forecasters fall on either side of this threshold: the learned forecaster behaves like $\sigma = 0.26$\,m and helps, constant velocity like $\sigma = 0.57$\,m and hurts.

Closing the loop moves this threshold.
In closed loop, contact stays close to the perfect-future level up to $\sigma = 0.4$\,m (0.59\% vs.\ 0.47\%), is still well below no prediction at $\sigma = 0.8$\,m (2.16\% vs.\ 4.08\%), and crosses it only at $\sigma \approx 1.10$\,m, almost three times the open-loop threshold.
The forecaster is unchanged; re-planning uses only the first second of each forecast, where the error is a third of its 3\,s value, and corrects it as soon as the others are observed again.
Both deployable forecasters are therefore on the helpful side (constant velocity now behaves like $\sigma \approx 0.94$\,m), and their ranking follows their accuracy.
The learned forecaster still behaves like $\sigma \approx 0.62$\,m, so better short-term forecasting would translate into safer motion.

\paragraph{Are route proposals and guidance both needed?}
\label{sec:ablation}
\begin{table}[t]
\centering
\small
\setlength{\tabcolsep}{2.5pt}
\resizebox{\linewidth}{!}{%
\begin{tabular}{l|cccccc}
\toprule
Variant (64 crowded tasks) & contact & pen. & torso pen. & furn. & path & runs \\
\midrule
Full model ($K{=}5$, guidance, 24-frame blend) & 1.46 & 23.4 & 5.5 & 0.03 & 4.88 & 4 \\
$K{=}3$ route proposals & 2.09 & 28.1 & 4.7 & 0.05 & 4.67 & 1 \\
$K{=}1$ (no route proposals) & 3.25 & 42.2 & 15.6 & 0.05 & 4.82 & 1 \\
no risk guidance (proposals only) & 16.18 & 75.0 & 39.1 & 0.40 & 4.32 & 1 \\
no seam blend$^\ddagger$ & 3.55 & 56.2 & 3.1 & 0.00 & 4.82 & 1 \\
12-frame blend & 2.05 & 32.8 & 3.1 & 0.00 & 4.85 & 1 \\
36-frame blend & 2.08 & 28.1 & 6.2 & 0.05 & 4.96 & 1 \\
+ sideways body proposals & 1.65 & 28.1 & 5.5 & 0.01 & 4.95 & 2 \\
30 denoising steps & 1.59 & 28.1 & 10.9 & 0.01 & 4.82 & 1 \\
100 denoising steps & 1.51 & 21.1 & 6.2 & 0.05 & 5.02 & 2 \\
union of predicted paths (static obstacles) & 1.58 & 25.0 & 7.8 & 0.12 & 4.97 & 1 \\
\midrule
Open loop, learned ($\lambda{=}0.02$, CVaR, $M{=}4$) & 4.32 & 40.6 & 20.3 & 0.13 & 5.14 & 6 \\
union of predicted paths (static obstacles) & 2.69 & 34.4 & 10.9 & 0.29 & 5.16 & 2 \\
$\lambda = 0.01$ & 4.84 & 48.4 & 21.9 & 0.20 & 4.85 & 1 \\
$\lambda = 0.05$ & 3.17 & 40.6 & 26.6 & 1.32 & 8.85 & 1 \\
$\lambda = 0.08$ & 2.44 & 43.8 & 21.9 & 2.19 & 11.80 & 1 \\
no furniture term & 2.67 & 32.8 & 12.5 & 2.96 & 5.16 & 1 \\
mean over futures & 4.10 & 38.0 & 17.2 & 0.10 & 5.11 & 3 \\
max over futures & 4.57 & 45.8 & 19.8 & 0.11 & 5.13 & 3 \\
single future ($M{=}1$) & 5.04 & 38.0 & 18.8 & 0.05 & 5.03 & 3 \\
recorded future, time-aligned & 0.89 & 15.1 & 4.2 & 0.09 & 4.86 & 3 \\
recorded future, union of paths & 1.81 & 21.9 & 9.4 & 0.56 & 5.04 & 2 \\
\bottomrule
\end{tabular}}
\caption{\textbf{Ablations.} Top: closed loop; bottom: open loop. Columns as in \cref{tab:main}; path: path length in m (real walkers: 5.12\,m). $^\ddagger$Earlier run with a temporal discount of 0.985 per frame, which we found to make no difference.}
\label{tab:ablation}
\end{table}

\Cref{tab:ablation} ablates the closed-loop planner (top) and the guidance (bottom) on the crowded subset.
Without route proposals ($K{=}1$), contact more than doubles (1.46\% $\to$ 3.25\%) and torso penetrations triple.
Without guidance, choosing among the five proposals alone is nearly as unsafe as the unguided generator (16.18\%): proposals pick a side, guidance shapes the body within it.

\paragraph{Does the timing of forecasts matter?}
Avoiding the union of all predicted paths at every frame instead of comparing frame $t$ with frame $t$ gives 1.58\% contact in closed loop (time-aligned: 1.46\%) and 2.69\% in open loop (4.32\%).
The gap comes from standing people: the learned forecaster predicts some drift for them, which the union still covers ($p=1.3\times10^{-4}$).
With the recorded future, time alignment wins (0.89\% vs.\ 1.81\%) and the union walks longer paths ($p=0.003$): timing is worth exploiting only when forecasts are accurate.

\paragraph{Does steering change how natural the motion looks?}
Guidance and re-planning keep the pose distribution of the unguided generator (FD$_\text{pose}$ 0.128 vs.\ 0.129) and bring velocities closer to the real walkers; stitching one-second segments raises foot skating (12.18 $\to$ 20.68\,cm/s).

\section{Limitations}
\label{sec:limitations}
Replayed people do not react to the generated person, so behavior that would make others yield is not rewarded; an action-conditioned world model evaluated against reactive agents is a natural next step.
Collisions with the scene are treated more coarsely than collisions with people: furniture is approximated by boxes on HIK, the furniture term covers only the pelvis, chest, neck and knees, and the scene metrics count only torso joints, so arms and legs can intersect furniture unpenalized and unmeasured; a whole-body scene clearance would close this gap.
The forecaster predicts pelvis paths and translates the current pose along them, so it does not anticipate limb motion.
Finally, only walking tasks are evaluated, and the closed-loop planner is slower than single-shot generation and increases foot skating.

\section{Conclusion}
\label{sec:conclusion}
We presented \paper, a closed-loop framework for generating goal-directed whole-body motion among real moving people: a learned forecaster predicts their futures, a time-aligned whole-body risk steers a frozen motion diffusion model, and a receding-horizon planner re-plans every second.
On a leave-one-out replay of real kitchens, it reduces body contact from 10.85\% to 0.81\%, below that of the real walkers, and outperforms crowd-navigation baselines.
Closing the loop raises the tolerable forecast error from about 0.4\,m to 1.10\,m at 3\,s: reliable generation among people needs less a perfect forecast than a strategy that acts robustly under an imperfect one.

\section*{LLM Usage Statement}
Generative AI tools were used in two limited ways.
First, an AI tool assisted in drawing the method overview figure (\cref{fig:overview}) from a sketch prepared by the authors.
Second, a large language model was used to correct grammar and improve the wording of the manuscript, paragraph by paragraph.
All technical content, experiments, results and conclusions are the authors' own, and the authors reviewed and take full responsibility for every part of the paper.

{
    \small
    \bibliographystyle{ieeenat_fullname}
    \bibliography{main}
}

\clearpage
\maketitlesupplementary
\appendix
\renewcommand{\thesection}{\Alph{section}}

This document gives the baseline settings referred to in the main paper (\cref{sec:supp_baselines}), implementation details (\cref{sec:supp_impl}), checks of the evaluation (\cref{sec:supp_eval}), evidence for claims stated without a table (\cref{sec:supp_evidence}) and the TRUMANS setup (\cref{sec:supp_trumans}).

\section{Baseline settings}
\label{sec:supp_baselines}
All baselines drive the same frozen Kimodo model with the same prompt, start, goal and time window.

\paragraph{ORCA and social force.}
The agent is simulated at 25\,fps among the replayed people, observed causally, and among furniture outlines.
The preferred velocity points to the goal with speed (remaining distance)/(remaining time), capped at 1.44\,m/s.
ORCA is a port of the RVO2 linear programs with time horizons of 2\,s for people and 1\,s for furniture, and responsibility 1 because replayed people do not yield.
\emph{Radii are set from the real walkers}: on the crowded subset their pelvis passes other pelvises at 0.43\,m (median) and furniture outlines at 0.20\,m, so we use 0.2\,m per person and 0.1\,m to furniture; larger radii make both planners stall more often.
The social force model uses a relaxation time of 0.5\,s and the repulsion $A e^{(r-d)/B}$ with $B{=}0.08$\,m.
We tuned $A$ in favor of the baseline: with $A{=}25$, 10 and 5\,m/s$^2$ the agent ends more than 0.5\,m from the goal in 49, 43 and 31 of the 64 crowded tasks; we use $A{=}5$.
Both choices use kitchen D: it is held out from the training and validation of the forecaster, while its 64 crowded tasks served to set the avoidance radii of the two reactive baselines and to select $A$.

\paragraph{Other baselines.}
Best-of-8 keeps the unguided sample with the lowest planning cost $C$ under the learned forecaster, at about the compute of one guided sample.
The detour planner scores its seven paths with the time-aligned CVaR risk of a 0.25\,m pelvis disc.
Scene-only guidance is our planner with the people removed from the cost.

\section{Implementation details}
\label{sec:supp_impl}
\paragraph{Body model.}
The 16 shared joints are the pelvis, chest, neck, head, shoulders, elbows, wrists, hips, knees and ankles; the 15 capsules have radii of 14\,cm (pelvis--chest), 11\,cm (chest--neck), 10\,cm (neck--head), 9\,cm (pelvis--hips), 7\,cm (shoulders, thighs), 5\,cm (upper arms, shins) and 4\,cm (forearms).

\paragraph{Forecaster.}
Forecasts are recomputed at every window from 1\,s of history (0.4\,s for constant velocity).
The learned forecaster is trained on all people of kitchens A--C (5\% of the tracks held out for validation) with AdamW, a one-cycle schedule (peak $10^{-3}$), batch size 512 and 8 epochs; samples that move more than 0.5\,m within 3\,s are weighted $3\times$.
Constant velocity also returns four futures: the extrapolation of the pelvis velocity over the last 0.4\,s, and three copies whose speed and direction are perturbed (standard deviations 25\% and 20$^\circ$).
\Cref{tab:supp_forecast} gives the accuracy of both on kitchen D; the errors quoted in the main paper are the best of the four futures.

\begin{table}[h]
\centering
\small
\setlength{\tabcolsep}{3.5pt}
\begin{tabular}{l|cc|cc}
\toprule
& \multicolumn{2}{c|}{all people} & \multicolumn{2}{c}{moving people} \\
Forecaster & 3\,s & 10\,s & 3\,s & 10\,s \\
\midrule
No prediction & 0.120 & 0.256 & 0.751 & 1.595 \\
Constant velocity (min of 4) & 0.140 & 0.465 & 0.485 & 1.801 \\
Learned (top mode) & 0.097 & 0.235 & 0.508 & 1.329 \\
Learned (min of 4) & \textbf{0.071} & \textbf{0.172} & \textbf{0.313} & \textbf{0.821} \\
\bottomrule
\end{tabular}
\caption{Pelvis displacement error (m) on the held-out kitchen D; moving: people who move more than 0.5\,m within 3\,s.}
\label{tab:supp_forecast}
\end{table}

\section{Is the evaluation reliable?}
\label{sec:supp_eval}
\paragraph{One walker at a time.}
Each task removes and regenerates exactly one walker; everybody else, including people who walk at the same time, stays real.
Regenerating several people at once would let generated people yield to each other, and no real reference would remain under identical conditions.

\paragraph{Per-person analysis.}
The 277 tasks come from 24 people, who contribute 1 to 57 tasks each, while our tests treat tasks as the unit.
Averaging contact per person first gives the same picture: 2.19\% for the real walkers, 9.74\% for the unguided generator, 2.06\% for closed loop without prediction, 1.36\% with constant velocity and 0.87\% for ours.
Ours has less contact than the unguided generator for 22 of the 24 people ($p{=}2.0\times10^{-5}$), than closed loop without prediction for 20 ($p{=}1.0\times10^{-4}$) and than the real walker for 18 ($p{=}0.001$).
Against constant velocity the per-person difference is not significant (12 people, $p{=}0.065$), whereas it is over tasks.

\paragraph{Seeds.}
Over the three seeds, closed-loop contact on the 277 tasks is 1.82, 1.60 and 2.12\% without prediction, 1.44, 1.63 and 1.54\% with constant velocity, and 0.73, 0.83 and 0.87\% for ours: the spread is small compared with the differences between forecasters.

\paragraph{Where the gains come from.}
\Cref{tab:supp_groups} splits the tasks by how close the real walker came to anyone.
The gains concentrate where people are close, and in the most crowded third ours stays below the real walkers (1.56\% vs.\ 4.50\%), so the average of Tab.~1 is not carried by easy tasks.

\begin{table}[h]
\centering
\small
\setlength{\tabcolsep}{3pt}
\resizebox{\linewidth}{!}{%
\begin{tabular}{l|ccc}
\toprule
Closest real encounter & $\le$ 0.53\,m & 0.53--0.77\,m & $>$ 0.77\,m \\
\midrule
Real person & 4.50 & 1.28 & 0.00 \\
Kimodo, start + goal & 18.49 & 10.77 & 3.20 \\
ORCA $\to$ Kimodo & 19.05 & 9.46 & 1.76 \\
Open loop, learned & 3.96 & 1.75 & 0.49 \\
Closed loop, no prediction & 3.41 & 1.71 & 0.41 \\
Closed loop, const.\ velocity & 2.97 & 1.32 & 0.31 \\
\textbf{Closed loop, learned (ours)} & 1.56 & 0.65 & 0.21 \\
\bottomrule
\end{tabular}}
\caption{Contact (\% frames) on the 277 HIK tasks, split into thirds by the minimum pelvis distance of the real walker to anyone.}
\label{tab:supp_groups}
\end{table}

\section{Evidence for claims of the main paper}
\label{sec:supp_evidence}
\paragraph{Guiding $x_t$ instead of editing $\hat{x}_0$ (Sec.~3.4).}
\Cref{tab:supp_where} is the pilot behind this choice.
If edits of $\hat{x}_0$ stop before the last steps, the denoiser restores the motion; if they continue to the end, the cost is reduced by an oscillating pelvis (path $\times 11$, acceleration $\times 150$).
Guiding $x_t$ through the denoiser keeps all features consistent.

\begin{table}[h]
\centering
\small
\setlength{\tabcolsep}{3pt}
\resizebox{\linewidth}{!}{%
\begin{tabular}{l|cccc}
\toprule
Variant (recorded future) & contact & furn. & path & accel. \\
\midrule
Real person & 12.3 & 0.0 & 6.14 & 4.8 \\
Unguided & 29.6 & 1.1 & 5.29 & 2.5 \\
\midrule
edit $\hat{x}_0$, stop at 80\% of steps & 28.9 & 1.1 & 5.30 & 2.5 \\
edit $\hat{x}_0$, until the last step & 9.2 & 2.9 & 57.75 & 387.8 \\
guide $x_t$ (ours) & \textbf{0.9} & \textbf{0.0} & 6.08 & 2.9 \\
\bottomrule
\end{tabular}}
\caption{Where to apply guidance: pilot on the 4 most crowded tasks with early settings ($\lambda{=}0.05$; larger step for the $\hat{x}_0$ edits). Contact, furn.: \% frames; path: m; accel.: m/s$^2$.}
\label{tab:supp_where}
\end{table}

\paragraph{Forecast error and safety (Fig.~4).}
\Cref{tab:supp_threshold} lists the numbers behind the figure.
A perturbation with parameter $\sigma$ has a mean displacement error over a task of about $0.70\,\sigma$.
On that scale the learned forecaster has an error of 0.22\,m and constant velocity 0.42\,m on the same tasks, \ie $\sigma \approx 0.31$ and 0.60\,m, which agrees with the equivalent errors read off the open-loop curve (0.26 and 0.57\,m): in open loop, the synthetic perturbation is a fair proxy for real forecast errors.
In closed loop the same forecasters behave like larger perturbations ($\sigma \approx 0.62$ and 0.94\,m), because the perturbation is idealized in two ways.
First, its error after 1\,s is a third of its 3\,s value, which is the figure used in Sec.~5.5; for the learned forecaster this ratio is 43\% over all people of kitchen D and 29\% for people who move.
Second, the perturbation is redrawn at every re-planning step, whereas a real forecaster repeats a mistake until the motion is observed; we consider this the main cause but did not measure it separately.
The closed-loop curve is thus optimistic for real forecasters, and short-term accuracy matters most.

\begin{table}[h]
\centering
\small
\setlength{\tabcolsep}{2.5pt}
\resizebox{\linewidth}{!}{%
\begin{tabular}{l|ccccccc|ccc}
\toprule
& \multicolumn{7}{c|}{recorded future with error $\sigma$ (m at 3\,s)} & \multicolumn{3}{c}{forecaster} \\
& 0 & 0.1 & 0.2 & 0.4 & 0.8 & 1.2 & 1.6 & none & c.v. & learned \\
\midrule
Open loop & 0.89 & 1.94 & 3.79 & 5.55 & 10.88 & 11.86 & 14.17 & 5.71 & 7.87 & 4.32 \\
Closed loop & 0.47 & 0.43 & 0.62 & 0.59 & 2.16 & 4.69 & 8.03 & 4.08 & 3.06 & 1.46 \\
\bottomrule
\end{tabular}}
\caption{Numbers behind Fig.~4: contact (\% frames) on the 64 crowded HIK tasks; c.v.: constant velocity.}
\label{tab:supp_threshold}
\end{table}

\paragraph{Naturalness (Sec.~5.5).}
\Cref{tab:natural} gives the full comparison.
Steering leaves the pose distribution of the generator unchanged and moves the velocity and speed distributions closer to the real walkers.
The cost is foot skating, which stitching one-second segments raises from 12.2\,cm/s in open loop to 20.7\,cm/s (unguided generator: 11.3\,cm/s); re-synthesizing the executed path in one guided pass recovers part of it (16.3\,cm/s) but raises contact from 0.73\% to 1.24\% on the same samples, so we report the planner without it.

\begin{table}[h]
\centering
\small
\setlength{\tabcolsep}{3pt}
\resizebox{\linewidth}{!}{%
\begin{tabular}{l|cccccc}
\toprule
Method (277 tasks) & FD$_{\text{pose}}\downarrow$ & FD$_{\text{vel}}\downarrow$ & speed W$_1\downarrow$ & accel. & detour & skate$\downarrow$ \\
& & & m/s & m/s$^2$ & & cm/s \\
\midrule
Real person & 0.000 & 0.000 & 0.000 & 5.78 & 1.34 & (40.8) \\
Kimodo, start + goal only & 0.129 & 0.965 & 0.166 & 2.90 & 1.14 & 11.3 \\
Best-of-8 & 0.126 & 0.965 & 0.169 & 2.90 & 1.15 & 10.5 \\
Detour planner $\to$ Kimodo & 0.138 & 1.294 & 0.232 & 2.30 & 1.07 & 14.0 \\
ORCA $\to$ Kimodo & 0.134 & 1.326 & 0.271 & 2.13 & 1.05 & 12.7 \\
Open loop, learned & 0.120 & 0.704 & 0.145 & 3.65 & 1.31 & 12.2 \\
Closed loop, learned (ours) & 0.128 & 0.684 & 0.126 & 3.87 & 1.20 & 20.7 \\
\quad + one-pass re-synthesis & 0.105 & 0.569 & 0.128 & 3.48 & 1.18 & 16.3 \\
\bottomrule
\end{tabular}}
\caption{Naturalness against the real walkers of the same tasks. FD: Fr\'echet distance of poses / joint velocities; W$_1$: Wasserstein distance of pelvis speeds; detour: path length over straight-line distance; skate: ankle speed during ground contact (the markerless reference is itself noisy).}
\label{tab:natural}
\end{table}

\section{TRUMANS scenarios}
\label{sec:supp_trumans}
\paragraph{Construction.}
From the test split we take walks of 4--10\,s with a displacement of at least 2\,m and keep the four longest of each scene: 63 walks in 18 scenes, which last 4.4--9.0\,s (median 6.0\,s).
For each walk and encounter type, a different walking clip is placed rigidly so that it meets the walker at 35--70\% of the walk with the heading of the type.
A placement is accepted if the pedestrian stays clear of the scene and passes within 0.6\,m of the real path, which yields 221 of 252 scenarios.
The ranking of Tab.~2 also holds for the two encounter types it does not list: when the pedestrian overtakes or stops on the path, ours reaches 1.56\% and 1.02\% contact, against 3.94\% and 3.40\% with constant velocity and 14.14\% and 15.24\% for closed-loop scene-only guidance.
The open-loop comparison of Sec.~5.4 (6.43\% vs.\ 9.03\%) is against open-loop scene-only guidance, the reference of that section; open loop without prediction reaches 8.10\% (Tab.~2).

\paragraph{SceMoS.}
We run the released SceMoS models without retraining, with the real start pose and the action annotations of the task; the unreleased feature statistics are recomputed with the authors' script.
SceMoS has no goal input, so its goal error reflects its design, not a failure.

\end{document}